\documentclass[11pt]{article}
\usepackage[preprint]{acl}
\usepackage{fontspec}
\newfontfamily\persianfont{Amiri-Regular.ttf}[Script=Arabic]
\newcommand{\persian}[1]{\mbox{\beginR\persianfont #1\endR}}
\usepackage{microtype}
\usepackage{graphicx}
\usepackage{booktabs}
\usepackage{amsmath}
\title{Persian Half-Spaces Expose Answer Instability\\
and Tokenization Sensitivity in Language Models}
\author{%
  \textbf{Kia Karbasi\textsuperscript{1}},
  \textbf{Kaveh Karbasi\textsuperscript{2}\thanks{Tempus AI, Inc. had no role in the
  planning, execution, funding, or review of this work.}} \\
  \normalfont
  \textsuperscript{1}University of California, Los Angeles (UCLA)
  \quad
  \textsuperscript{2}Tempus AI, Inc. \\
  \normalfont\normalsize\href{mailto:kiakarbasi@g.ucla.edu}{\texttt{kiakarbasi@g.ucla.edu}}}
\hypersetup{pdftitle={Persian Half-Spaces Expose Answer Instability and Tokenization Sensitivity in Language Models},pdfauthor={Kia Karbasi, Kaveh Karbasi}}

\begin{document}
\maketitle

\begin{abstract}
In Persian, a half-space (zero-width non-joiner) keeps letters from joining without adding a visible gap. Omitting it or using an ordinary space can preserve the intended reading. How a tokenizer splits the text can affect both the measured distance between spellings and the answer a model favors. In this paper, we first test whether four quantized models answer consistently across these variants on 16,529 PersianMMLU questions. Parsed responses change on 8.29--14.08\% of questions. Gains in correct answers largely offset losses, leaving overall accuracy within 0.29 percentage points of the original. Second, we find that a single merge explains a drop in token edit distance by shortening the encoding of the original text. Third, in a separate test with two models, we show that moving one boundary at fixed prompt text and token count changes the highest-scoring answer label in 97 of 1,800 comparisons. Overall accuracy can hide sensitivity to small spelling edits.
\end{abstract}

\section{Introduction}

In Persian writing, the half-space is a zero-width non-joiner (ZWNJ, \texttt{U+200C}) that prevents neighboring letters from joining without inserting a visible space. The verb \textit{miravam} (`I go') can be written with a half-space (\persian{می‌روم}), with the mark omitted (\persian{میروم}), or with an ordinary space (\persian{می روم}) \citep{bertoldi2013fbk}. Both edits are common \citep{doostmohammadi2020joint,ebrahimkhani2025perspacor} and can preserve the intended reading. When such orthographic variation persists in training corpora, it may influence both the subword vocabularies learned by tokenizers and the spelling patterns learned by language models \citep{ebrahimkhani2025perspacor,wegmann2025tokenization}. A language model that is sensitive to these edits may answer a different set of questions correctly even when its overall accuracy barely changes.

\citet{zakershahrak2025hnet} varied the level of ZWNJ corruption. \citet{altintas2026toksuite} inserted zero-width characters into Persian text as part of a multilingual test of orthographic robustness. Deleting ZWNJs had little effect on F1 across five Persian named entity recognition systems \citep{gagnier2026orthographic}. Removing diacritics from 2,437 ArabicMMLU questions changed mean accuracy across nine models from 65.5\% to 65.2\% \citep{inoue2026diacritics}. Behavioral testing and studies of multiple-choice option order motivate measuring response stability alongside accuracy \citep{ribeiro2020checklist,hanna2026stable}. We compare deletion and space replacement at matched sites and track which answers change, which become correct, and which become incorrect.

Prior work has linked changes in tokenization to sensitivity to text noise \citep{chai2024falling,tao2026noise} and tested alternative encodings of the same text \citep{geh2024signal,zheng2025broken,ghosh2026languages}. We isolate two effects. First, we toggle a single merge rule to trace a gap in token edit distance to the encoding of the original text. We then move one token boundary at a time to test whether a model's preferred answer label can change with the prompt text and token count held fixed.

\section{Matched Persian Half-Space Edits}

\begin{figure*}[t]
\centering
\includegraphics[width=\textwidth]{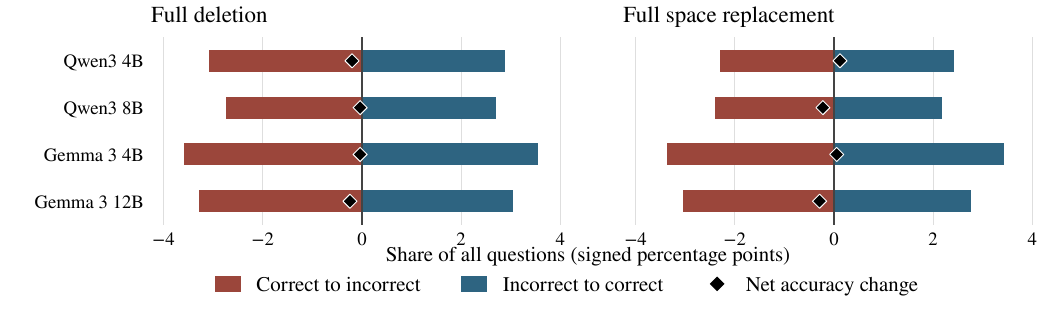}
\caption{Full edits on 16,529 PersianMMLU questions per checkpoint. Bars show the shares that became incorrect (left) or correct (right). Diamonds show the signed sum of those shares, the net accuracy change.}
\label{fig:turnover}
\end{figure*}

\paragraph{Design.}
We select PersianMMLU \citep{ghahroodi2024khayyam} questions with at least one ZWNJ in the stem or options. Automated filters screen for spelling- or word-boundary-sensitive questions and for duplicates of the keyed option. We retain 16,529 questions across 38 subjects. We compare the original with two full edits, deleting every ZWNJ or replacing each with an ASCII space. Option order, instructions, and answer keys stay fixed. For the 8,395 questions with at least four eligible sites, we also vary the fraction of sites edited. A seeded ordering yields nested sets of sites at four nominal doses (25\%, 50\%, 75\%, and 100\%). Deletion and replacement target the same sites at each dose.

\paragraph{Scoring.}
We run four Q4\_K\_M quantized checkpoints locally with their chat templates and temperature zero. We use Qwen3 4B and 8B \citep{qwen2025qwen3} and instruction-tuned Gemma 3 4B and 12B \citep{gemma2025gemma3}. We ask for an option index and compare the parsed response to the original answer key. An invalid output counts as incorrect and is a distinct outcome when measuring answer switches. We also compute the switch rate among pairs with valid responses in both conditions.

\paragraph{Gains and losses largely cancel.}
Original accuracy ranges from 29.10\% to 41.70\%. Across the eight checkpoint--edit comparisons, estimated full-edit accuracy changes range from $-0.29$ to $+0.12$ percentage points (pp). The simultaneous 95\% paired confidence intervals all lie within $[-0.81,+0.61]$ pp. Gains and losses largely offset each other (Figure~\ref{fig:turnover}). Parsed responses change on 8.29--14.08\% of questions, or 8.07--13.48\% among valid pairs. Depending on the checkpoint, 10.59--17.55\% of questions answered correctly in the original condition become incorrect under at least one of the two full edits.

\begin{figure*}[t]
\centering
\includegraphics[width=\textwidth]{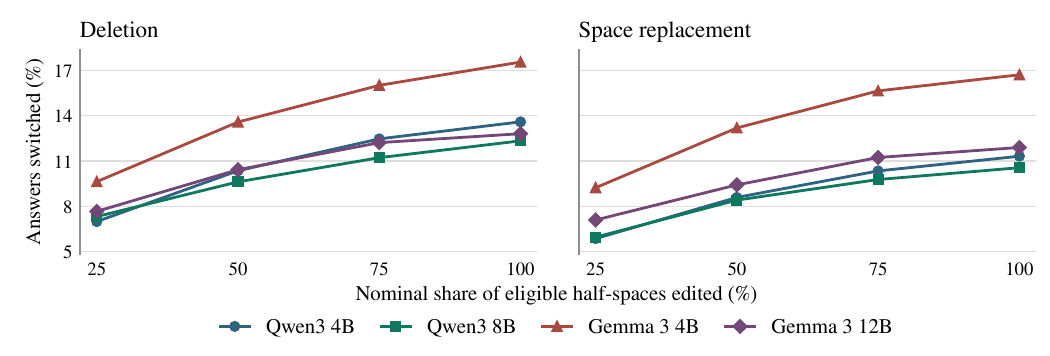}
\caption{Matched dose curves on 8,395 PersianMMLU items per checkpoint. Every point compares the edited answer with its unedited counterpart. At each dose, deletion and replacement target the same set of sites.}
\label{fig:doses}
\end{figure*}

On the matched dose cohort, the switch rate rises at every step for all eight checkpoint--edit curves, from 5.84--9.63\% at 25\% to 10.55--17.58\% at 100\% (Figure~\ref{fig:doses}). Of 24 adjacent dose contrasts per outcome, 22 increases in switch rate and 13 increases in newly incorrect responses among originally correct items meet the 0.05 threshold after Holm adjustment across the 48 tests. Estimated accuracy stays within 0.70 pp of the original at every dose. Deletion produces switch rates 0.37--2.29 pp higher than space replacement when editing the same sites. Ten of the 16 matched checkpoint--dose comparisons meet the 0.05 threshold in a separate Holm adjustment.

\section{One Merge Explains a Distance Gap}

\begin{table}[b]
\centering
\small
\begin{tabular}{lrr}
\toprule
Tokenizer & Deletion & Space \\
\midrule
128K released & 8.94 & 11.14 \\
128K plus one merge & 4.97 & 7.17 \\
160K released & 5.04 & 7.20 \\
160K minus one merge & 9.01 & 11.17 \\
\bottomrule
\end{tabular}
\caption{Mean token-ID Levenshtein distance from the original in 24,847 original--deletion--replacement triplets.}
\label{tab:toggle}
\end{table}

We measure Levenshtein distance between the token IDs of original and edited inputs, dividing by the length of the longer sequence to obtain normalized distance. On the PersianMMLU dose cohort, space replacement yields a higher mean normalized distance and fewer answer switches than deletion at every dose with each checkpoint's own tokenizer. Across the fully edited versions of 24,847 items from FarsTail \citep{amirkhani2020farstail}, ParsiNLU \citep{khashabi2021parsinlu}, and PersianMMLU, space replacement also has a higher mean normalized distance in 88 of 96 tokenizer configurations.

We trace a sharp drop in raw distance between two TokEval tokenizers \citep{meister2026tokeval} with nested byte-pair encoding (BPE) merge lists \citep{sennrich2016neural}.\footnote{The 128K and 160K clean balanced BPE assets come from the \href{https://huggingface.co/cmeister/tokenizer-lm-ablations}{tokenizer ablation release}, revision d163a53.} The 160K tokenizer has a rule that combines the two byte-level pieces of a standalone ZWNJ into one token. We add that rule to the 128K tokenizer and allocate one new ID. We also remove the rule from the 160K tokenizer while retaining its vocabulary entry. Existing IDs, normalization, pre-tokenization, and all other merge rules stay fixed within each comparison.

Adding the rule reduces raw distance by 3.971 operations per input for each edit. Removing it increases distance by the same amount (Table~\ref{tab:toggle}). In each ablation, all 49,694 edited inputs have identical token sequences before and after the rule change. The shorter encoding of the original text accounts for the full drop in distance between the releases, with a small offset from the remaining vocabulary changes. This result concerns the distance metric. Measuring how the rule affects predictions would require a model with compatible weights.

\section{Moving a Boundary at Fixed Text}

\begin{table}[t]
\centering
\small
\setlength{\tabcolsep}{4pt}
\begin{tabular}{lrrrr}
\toprule
Checkpoint & Original & Delete & Space & Total \\
\midrule
Qwen3 4B & 7 & 12 & 13 & 32 \\
Gemma 3 4B & 20 & 26 & 19 & 65 \\
\midrule
Both & 27 & 38 & 32 & 97 \\
\bottomrule
\end{tabular}
\caption{Replay-confirmed changes in the highest-scoring answer label. Each checkpoint--text cell contains 300 comparisons.}
\label{tab:boundary}
\end{table}

Model rankings can depend on how the space before an answer letter is tokenized \citep{sanzguerrero2025mind}. We move one boundary inside the prompt and keep the text fixed. We replace one adjacent token pair with another that decodes to the same bytes, with the split moved to a different character boundary. Prompt length in tokens, token positions outside the pair, model weights, and answer-label IDs stay fixed. We select 300 examples, 75 each from FarsTail, ParsiNLU entailment, ParsiNLU multiple choice, and PersianMMLU. Each example admits an alternative near the same original half-space site for both 4B checkpoints and all three text conditions. We select examples using text and tokenization before scoring. In the canonically tokenized original benchmark inputs used for screening, each replacement ID occurs individually and every new pair is unattested.

We score the valid single-token answer labels at the next-token position. To verify each observed label change, we replay the pair with the canonical and alternative sequences in the opposite order and use duplicate canonical sequences to measure numerical drift. All 97 changes across 1,800 comparisons reproduce above the replay tolerance, including 27 on the original text (Table~\ref{tab:boundary}). In 94 cases, for both sequences, the winning label's next-token probability exceeds the combined mass of all tokens outside the label set by more than the numerical tolerance. The greedy next token therefore also changes in those cases. In each of the six checkpoint--text combinations, the median absolute change in the correct label's probability, normalized over the valid labels, is at most 0.019 pp. The share of ordinary spelling-edit effects attributable to segmentation remains open.

\section{Conclusion}

Our experiments yield three main findings.

First, a model can score almost the same on two versions of a Persian benchmark and still get a different set of questions right. Comparing answers question by question shows how often models switch responses after a half-space edit and where those switches lead to gains or losses in accuracy.

Second, looking at both token sequences showed why the edit distance fell in the merge experiment. The original text took fewer tokens to encode.

Third, moving a single boundary at fixed text and token count showed that segmentation alone can change which answer label scores highest.

How much this explains the effects of ordinary half-space edits remains open.

\section*{Limitations}

The spelling analysis selects benchmark items with existing half-spaces and uses one seeded site ordering per item. The answer key is held fixed by design. Estimating how often the edits preserve the intended reading would require blinded review by fluent Persian readers. Repeated generation on identical prompts would help quantify background variation in the spelling experiment. The fixed-text experiment measures numerical drift with duplicate canonical sequences and covers selected alternatives near a half-space on two quantized checkpoints. Its label-change rate applies to that selected cohort. A matched intervention at other boundaries could test how specific the effect is to half-spaces.

\section*{Ethical Considerations}

We study model responses to variation in Iranian Persian writing. Decisions about normalization in natural text require evidence from language users. The PersianMMLU access terms specify noncommercial academic use and restrict derivative works \citep{raia2024khayyamcard}. We report aggregate PersianMMLU results from local inference.

\section*{Acknowledgments}

ChatGPT and Codex assisted with drafting, literature search, analysis of saved results, and preparation of the manuscript and figures.

\bibliography{references}

\appendix
\section{Benchmark and scoring details}

The PersianMMLU release has 20,805 items. Screening removes 3,965 without a ZWNJ, 308 flagged by wording patterns, and three with duplicates of the keyed option after normalization. A check for exact duplicates of the keyed option after editing yields zero further exclusions. We rank sites by SHA-256 with seed 42 and round fractional site counts to the nearest integer, with ties rounded up. Local generation uses an 8,192-token context and asks for the one-based index of the correct option.

The full-edit accuracy estimates use paired Wald intervals with Bonferroni correction over four checkpoints and two edit types. Adjacent dose contrasts use one-sided exact tests on discordant pairs. The 24 switch contrasts and 24 introduced-error contrasts form one Holm family. The introduced-error comparisons use only questions answered correctly in the original condition. The 16 one-sided deletion--replacement contrasts form a separate Holm family. Table~\ref{tab:full} gives full-edit results by checkpoint.

\begin{table}[b]
\centering
\small
\setlength{\tabcolsep}{3pt}
\begin{tabular}{llrrr}
\toprule
Checkpoint & Edit & $\Delta$ acc. & Switch & Valid switch \\
\midrule
Qwen3 4B & Delete & $-0.20$ & 11.16 & 10.13 \\
 & Space & $+0.12$ & 9.24 & 8.38 \\
Qwen3 8B & Delete & $-0.04$ & 9.84 & 9.62 \\
 & Space & $-0.22$ & 8.29 & 8.07 \\
Gemma 3 4B & Delete & $-0.04$ & 14.08 & 13.48 \\
 & Space & $+0.05$ & 13.26 & 12.73 \\
Gemma 3 12B & Delete & $-0.24$ & 10.46 & 10.39 \\
 & Space & $-0.29$ & 9.81 & 9.66 \\
\bottomrule
\end{tabular}
\caption{Full-edit PersianMMLU results. Accuracy changes are in pp. Switch rates are percentages of all pairs or pairs valid in both arms.}
\label{tab:full}
\end{table}

\section{Intervention checks}

\paragraph{Merge.}
The released 128K and 160K tokenizers have nested merge lists and identical IDs for shared entries. The rule merges the byte-alphabet symbols \texttt{U+00E2 U+0122} and \texttt{U+012E}. Its output ID in the 160K tokenizer is 153,509. The 128K tokenizer with the added rule uses a newly allocated ID. We encode JSON input objects with unescaped Unicode, without special tokens, padding, or truncation. There are 24,847 inputs per condition. The 96 configurations include 94 distinct tokenizer files by SHA-256.

\paragraph{Boundary.}
We search for UTF-8 character boundaries within 16 bytes of the position of the original half-space, mapped to the current version of the same field, and verify exact decoded byte equality. We score the same GGUF checkpoints in llama.cpp b13023. For each pair, $\epsilon$ is the larger of the maximum answer-label log-probability discrepancies between duplicate canonical scores and between original and reversed-order scores. Replay must reproduce both winning labels, and each original winning margin must exceed $2\max(\epsilon,10^{-6})$ nats. For the full-vocabulary check, we require the winning label's probability to exceed the unscored mass by more than $10^{-6}$ in both sequences. On this cohort, direct next-token scoring of canonical inputs and ordinary generation agree on 1,189 of 1,200 decisions about whether a full spelling edit changes the answer. Both identify 90 of the 101 switches observed in either mode.

\section{Predicting newly incorrect answers}

We use five-fold validation to predict which originally correct PersianMMLU responses become incorrect under full edits, grouping all versions of each question in the same fold. Adding normalized token-ID distance to controls for text length, edit counts, edit type, subject, and checkpoint raises AUROC from 0.615 to 0.616. Adding token-count and boundary features as well raises AUROC to 0.624 and reduces the Brier score by 0.21\% relative to baseline.

\end{document}